\documentclass[10pt,twocolumn,letterpaper]{article}
\usepackage[pagenumbers]{cvpr}
\usepackage{cuted}
\usepackage{colortbl}
\usepackage{multirow}
\usepackage{flafter}

\patchcmd{\abstract}{\vspace*{12pt}}{\vspace*{0pt}}{}{}
\patchcmd{\endabstract}{\vspace*{12pt}}{\vspace*{0pt}}{}{}

\DeclareRobustCommand{\genloop}{\scalebox{1.05}{\textsc{GenLoop}}}

\definecolor{cvprblue}{rgb}{0.21,0.49,0.74}
\usepackage[pagebackref,breaklinks,colorlinks,allcolors=cvprblue]{hyperref}
\usepackage{marvosym}
\hypersetup{
  pdftitle={GenLoop: Adaptive Looped Diffusion Transformer for Video Generation},
  pdfauthor={Shuyao Shang, Qiushi Yang, Zihao Wang, Xiaoyuan Zhang, Lin Song, Haoyang Huang, Lue Fan, Zhaoxiang Zhang}
}
\title{\genloop{}: Adaptive Looped Diffusion Transformer for Video Generation}
\author{%
  Shuyao Shang\textsuperscript{1*}\quad Qiushi Yang\textsuperscript{2*}\quad
  Zihao Wang\textsuperscript{3*}\quad Xiaoyuan Zhang\textsuperscript{4}\\[2pt]
  Lin Song\textsuperscript{2}\quad Haoyang Huang\textsuperscript{2}\quad
  Lue Fan\textsuperscript{1\Letter}\quad Zhaoxiang Zhang\textsuperscript{1\Letter}\\[5pt]
  \normalsize\textsuperscript{1}NLPR, Institute of Automation, Chinese Academy of Sciences (CASIA)\\
  \normalsize\textsuperscript{2}Joy Future Academy, JD\qquad
  \textsuperscript{3}City University of Hong Kong\qquad
  \textsuperscript{4}Peking University\\[3pt]
  \small\textsuperscript{*}Equal contribution\qquad \Letter\,Corresponding authors
}
\begin{document}

\maketitle

\begin{strip}
  \centering
  \makebox[0.95\linewidth][l]{%
    \hspace*{-0.02\linewidth}%
    \includegraphics[width=0.95\linewidth]{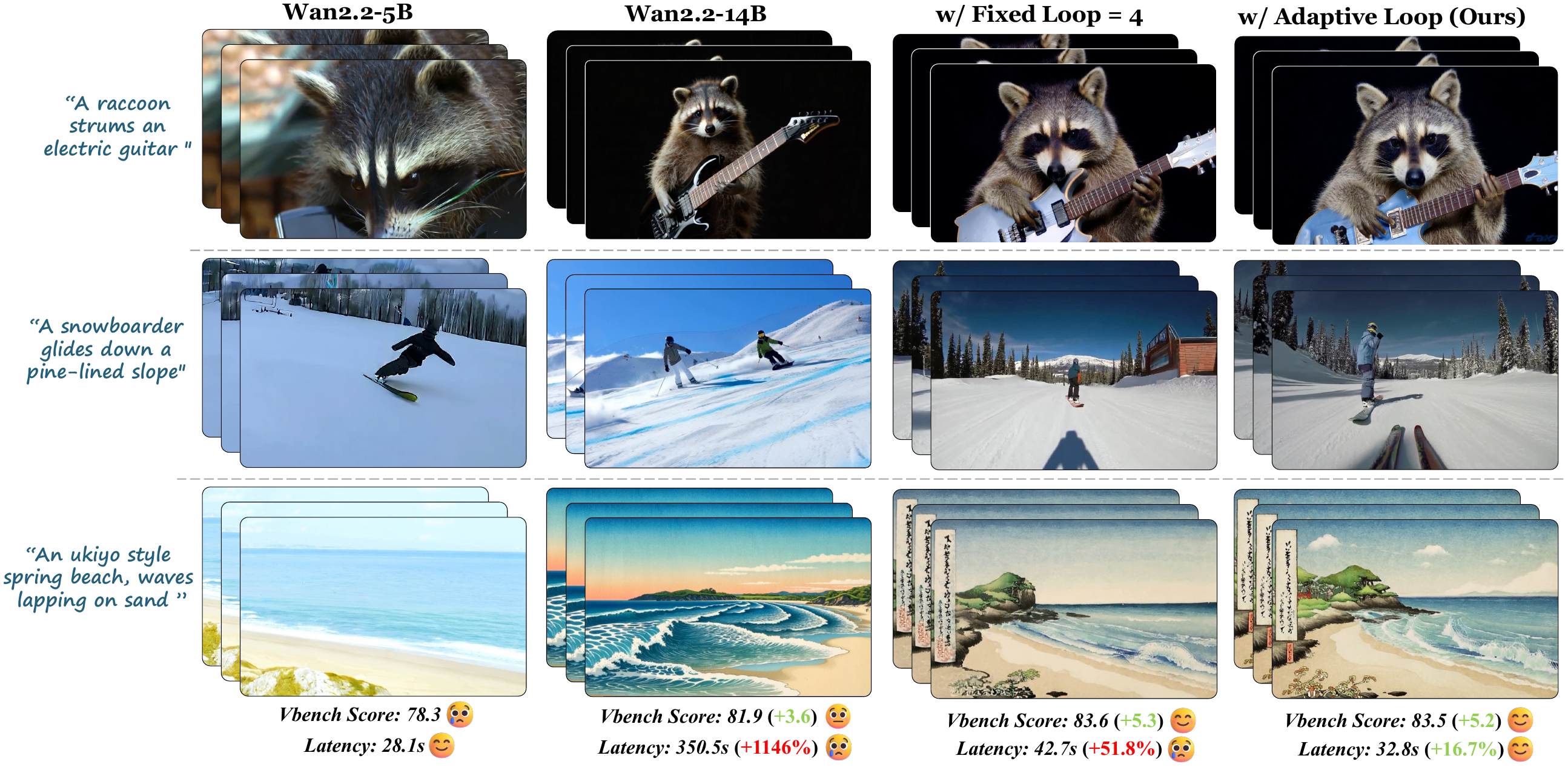}%
  }
  \par
  \captionsetup{hypcap=false}
  \vspace{-0.7em}
  \captionof{figure}{
  We introduce \textbf{\genloop{}}, a Looped Video DiT framework that adaptively allocates computation across denoising steps. \genloop{} formulates loop-depth allocation as a \textit{sequential decision-making problem} and dynamically selects the loop depth based on the evolving generation state. Compared with the larger Wan2.2-14B and fixed four-loop inference, \genloop{} substantially reduces inference latency while achieving comparable or better generation quality.
  }
  \label{fig:teaser}
  \captionsetup{hypcap=true}
\end{strip}

\begin{abstract}
Denoising difficulty in video generation varies substantially across steps, yet existing methods typically rely on uniform per-step computation or rigid stage-wise switching, limiting the flexibility of computation allocation.
To address this limitation, we propose \textbf{\genloop{}}, a Looped Video DiT framework that dynamically allocates computational depth according to the evolving generation state.
We first construct a multi-exit Looped Video DiT and train it with {Progressive Multi-Exit Distillation (PMD)} to enable reliable denoising at different loop depths.
We then formulate loop-depth allocation as a sequential decision-making problem and introduce an autoregressive routing policy conditioned on the current generation state and denoising history.
To optimize this policy, we define a trajectory-level utility that balances generation quality and computational cost, and develop a two-stage optimization strategy consisting of offline {Utility-Weighted Regression (UWR)} followed by online {Utility-Guided Policy Optimization (UGPO)}.
Extensive experiments on VBench and VBench 2.0 demonstrate that \genloop{} outperforms larger video generation models while substantially reducing latency compared with full-depth looping at comparable generation quality.
\end{abstract}

\section{Introduction}
\label{sec:intro}

Flow matching-based video generation models~\cite{lipman2023flowmatchinggenerativemodeling,ma2024sit,ICLR2025_3ab228c4,wan2025wanopenadvancedlargescale} rely on computationally intensive multi-step spatiotemporal denoising, resulting in substantial inference costs~\cite{liu2025teacache,zhao2025pab,lyu2025fastercache}. However, computational demands vary across denoising steps and generation states~\cite{moon2024earlyexiting,zhao2025dydit,song2025flowblendingstageawaremultimodelsampling}: complex motion and object interactions may require more extensive feature refinement, whereas simpler or more stable states require less~\cite{kahatapitiya2025adacache,yuan2025dlfrgen}. Existing methods address this variation by switching between models or experts of different capacities~\cite{cheng2025srdiffusionacceleratevideodiffusion,wan2025wanopenadvancedlargescale}. However, these approaches typically rely on predefined model configurations with separate parameters, making it difficult to share spatiotemporal modeling capabilities across different computational scales and denoising steps. We therefore ask: \textit{Can a single video diffusion model dynamically allocate computation across denoising steps based on the evolving generation state} ?

Inspired by the ability of \textit{Looped Transformers} to flexibly scale computational depth in large language models~\cite{geiping2025latent,zhu2026scalinglatentreasoninglooped}, we explore iterative computation for video generation. By repeatedly executing parameter-shared Transformer blocks, looping enables deeper spatiotemporal feature refinement without increasing model parameters, while the adjustable number of loops allows computation to be allocated on demand. Unlike existing Looped DiT methods that apply a fixed loop depth across all denoising steps~\cite{chng2026looped,derakhshani2026liftloopflowtransformers}, we aim to maintain accurate denoising predictions across different loop depths while allocating computation according to the needs of each evolving generation state. To this end, we propose \textbf{\genloop{}}, which trains a looped backbone for reliable denoising at varying depths and learns a routing policy for adaptive loop-depth selection across denoising steps.

To enable reliable denoising at different loop depths, we develop a \textbf{Multi-exit Looped Video DiT} initialized from a pretrained backbone. Since the early and final layers handle feature encoding and velocity prediction~\cite{geiping2025latent,derakhshani2026liftloopflowtransformers}, we apply parameter-shared looping only to the intermediate layers, focusing iterative computation on spatiotemporal feature refinement. To support inference at varying loop depths, we apply flow-matching supervision to all loop exits, directly training each exit to predict the target velocity. We further find that shallow exits may struggle to produce reliable predictions under ground-truth supervision alone, and therefore introduce \textbf{Progressive Multi-Exit Distillation (PMD)}, which gradually increases the weight of the deepest exit's predictions as soft targets for shallower exits to improve accuracy and consistency across loop depths.

With a looped backbone capable of multi-depth prediction, the next challenge is to adaptively allocate computation along the denoising trajectory. Since the selected loop depth of each denoising step affects latent states of subsequent denoising steps, we \textbf{formulate depth allocation as a sequential decision-making problem}, where a trajectory represents the complete sequence of latent states and corresponding loop-depth decisions throughout the denoising process. Without ground-truth supervision for optimal depth decisions, we learn the routing policy through a two-stage offline-to-online strategy, based on a shared trajectory-level utility balancing generation quality and computational cost. In the offline stage, we sample multiple denoising trajectories by exploring different loop-depth allocations across denoising steps and filter out low-quality ones. We then initialize the routing policy through \textbf{Utility-Weighted Regression (UWR)}, assigning higher weights to retained trajectories with higher utility. Building on this, we further introduce online \textbf{Utility-Guided Policy Optimization (UGPO)} to optimize the routing policy through online exploration, which further encourages the router to reduce redundant computation while preserving generation quality.

We conduct extensive experiments on VBench~\cite{huang2024vbench} and VBench 2.0~\cite{zheng2025vbench2}.
As shown in Fig.~\ref{fig:teaser}, \genloop{} not only outperforms larger video generation models but also substantially reduces inference latency compared with full-depth looping while maintaining comparable generation quality, highlighting the potential of \genloop{} for efficient and high-quality video generation.
Our main contributions are summarized as follows:

\begin{itemize}
    \item We propose \genloop{}, a Looped Video DiT framework that dynamically allocates computation across denoising steps based on the evolving generation state.

    \item We formulate loop-depth allocation as a sequential decision-making problem and learn an adaptive routing policy through offline UWR and online UGPO.

    \item Extensive experiments demonstrate that \genloop{} outperforms larger video generation models while substantially reducing latency compared with full-depth looping at comparable generation quality.
\end{itemize}

\begin{figure*}[t]
    \centering
    \includegraphics[width=\textwidth]{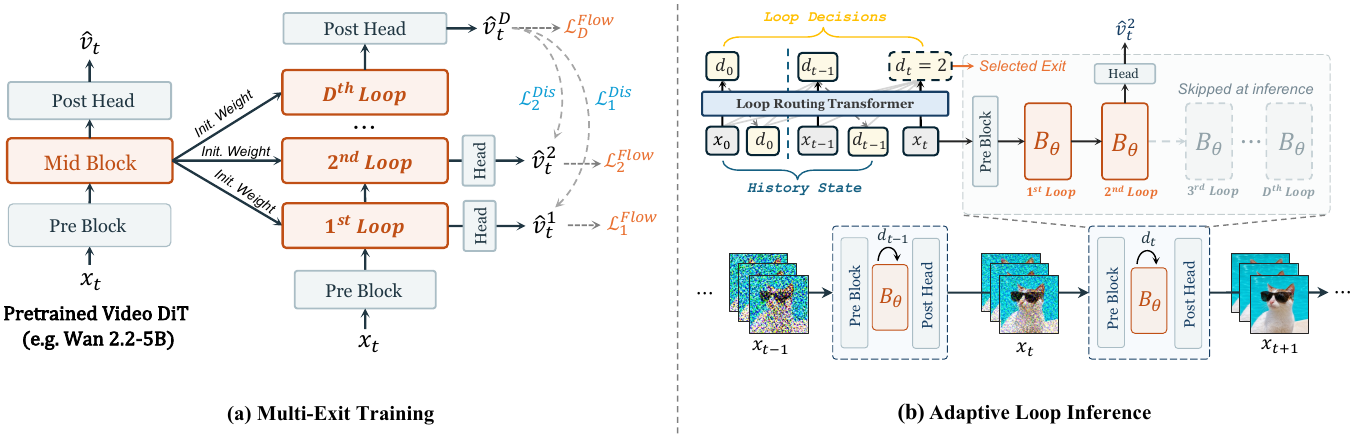}
    \vspace{-2em}
    \caption{\textbf{Pipeline of \genloop{}.}
    (a) Multi-Exit Training: The looped backbone is initialized from a pretrained Video DiT and repeatedly executes parameter-shared intermediate layers, with flow-matching supervision at all exits and PMD progressively distilling the deepest exit's predictions into shallower exits.
    (b) Adaptive Loop Inference: The router selects the loop depth at each denoising step based on the current generation state and denoising history, and outputs the velocity prediction at the selected exit. Text condition is omitted for clarity.}
    \vspace{-1em}
    \label{fig:overview}
\end{figure*}

\section{Related Work}

\subsection{Looped Transformers}

Looped Transformers extend model depth by repeatedly executing parameter-shared layers without increasing model parameters~\cite{graves2016act,dehghani2019universal,raposo2024mixturedepths}. In language models, Ouro~\cite{zhu2026scalinglatentreasoninglooped}, MoR~\cite{NEURIPS2025_8b08bbf8}, and TaH2~\cite{you2026improvingtesttimescalingadaptive} introduce learnable exit mechanisms, lightweight routers, and lookahead depth supervision, respectively, enabling token-level adaptive computation. In visual generation, ELT~\cite{goyal2026elt} employs intra-loop self-distillation for elastic-depth inference, Looped-DiT~\cite{chng2026looped} improves image synthesis through deep supervision and self-modulated attention, and LiFT~\cite{derakhshani2026liftloopflowtransformers} enables inference-time depth extrapolation through depth regression. However, existing looped generative methods still employ a fixed number of loops across denoising steps. In contrast, \genloop{} explores a Looped Video DiT with adaptive loop-depth allocation, dynamically adjusting the loop depth at each denoising step according to the evolving generation state to balance generation quality and inference efficiency.

\subsection{Adaptive Compute in Video Diffusion Models}

To address varying computational demands across video denoising steps, existing methods adjust model capacity according to the noise level~\cite{anagnostidis2025flexidit,zhao2026dyditpp}. SRDiffusion~\cite{cheng2025srdiffusionacceleratevideodiffusion} employs large and small models at high- and low-noise stages, respectively, to balance structural modeling and detail refinement. Wan2.2-A14B~\cite{wan2025wanopenadvancedlargescale} also adopts separate experts for high- and low-noise stages, while FlowBlending~\cite{song2025flowblendingstageawaremultimodelsampling} employs stage-aware multi-model sampling to allocate greater capacity at the beginning and end of denoising. Dynamic-in-Few-Step~\cite{cheng2026dynamicinfewstepunifyingdynamiccomputation} instead combines few-step distillation with structural sparsification to construct submodels with different computational costs. However, these approaches typically rely on separate model weights or stage-specific substructures. In contrast, \genloop{} adjusts loop depth within a parameter-shared backbone at each denoising step, enabling fine-grained, state-dependent computation allocation.

\section{Method}
\label{sec:method}

\genloop{} first trains a Multi-exit Looped Video DiT to enable reliable denoising predictions at different loop depths (Sec.~\ref{sec:backbone}).
It then learns an adaptive routing policy through a two-stage utility-guided strategy: offline UWR initializes the policy by weighting quality-filtered trajectories according to their utility (Sec.~\ref{sec:weighted_reg}), while online UGPO further optimizes it using trajectory-level utility as the reward (Sec.~\ref{sec:ugpo}). The overall pipeline is illustrated in Fig.~\ref{fig:overview}.

\subsection{Looped Video DiT}
\label{sec:backbone}

\paragraph{Pretrained Video DiT with Mid-Layer Looping.}
To preserve the spatiotemporal modeling capabilities and generative priors of pretrained Video DiTs~\cite{Peebles_2023_ICCV,ma2025latte,yang2025cogvideox}, we construct a looped backbone from Wan2.2-5B~\cite{wan2025wanopenadvancedlargescale}. Rather than looping the entire backbone, we divide it into three modules initialized from pretrained weights: a pre-block $P_\phi$ for feature encoding, a parameter-shared looped core $B_\theta$ for iterative refinement, and a post-head $H_\psi$ for velocity prediction. Given a noisy latent $x_t$, timestep $t$, and text condition $c$, the hidden states $u^{(d)}$ and velocity predictions $\hat v_t^{d}$  at different loop depths are defined as:
\begin{equation}
\begin{aligned}
 u^{(0)} &= P_\phi(x_t;t,c),\\
 u^{(d)} &= B_\theta(u^{(d-1)};t,c),\quad 1\le d\le D,\\
 \hat v_t^{d} &= H_\psi(u^{(d)};t,c).
\end{aligned}
\label{eq:loop}
\end{equation}
The final module $H_\psi$ is shared across all exits~\cite{elhoushi2024layerskip}, mapping features from different depths to velocity predictions without exit-specific parameters. During inference, the looped core executes $d_t$ iterations, followed by a single execution of $H_\psi$ at the selected exit, enabling flexible computational depth within a single model.

\begin{figure}[t]
  \centering
  \includegraphics[width=0.99\columnwidth]{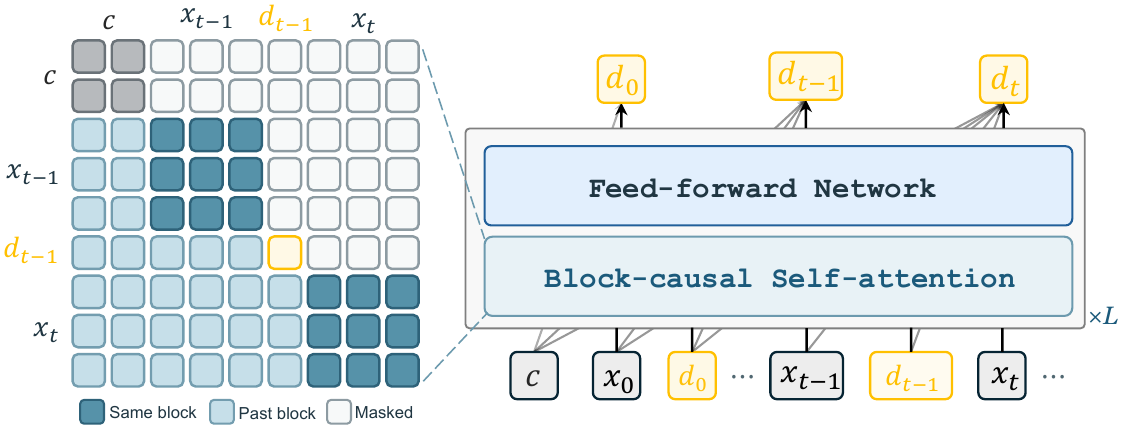}
  \vspace{-0.5em}
  \caption{\textbf{Architecture of the Loop Routing Transformer.}
  At each denoising step, the Loop Routing Transformer integrates the current video latent, historical latents, and previous loop-depth decisions through block-causal attention, enabling autoregressive loop-depth decisions throughout the denoising process.}
  \vspace{-1em}
  \label{fig:router}
\end{figure}

\vspace{-1em}
\paragraph{Progressive Multi-Exit Distillation (PMD).}
To enable accurate velocity prediction across different loop depths, we apply flow-matching supervision to all exits~\cite{lee2015deeplysupervised}. Let $x_{\mathrm{data}}$ denote the clean video latent, $\epsilon\sim\mathcal{N}(0,I)$, and $t\in[0,1]$. Along the interpolation path $x_t=(1-t)\epsilon+t x_{\mathrm{data}}$, each exit predicts the ground-truth velocity $v=x_{\mathrm{data}}-\epsilon$, with the flow-matching loss 
\begin{equation}
\mathcal{L}_d^{\mathrm{Flow}}=\|\hat v_t^{d}-v\|_2^2.
\end{equation}
However, shallow exits perform fewer refinement iterations and may produce less reliable predictions for challenging generation states. Inspired by ELT~\cite{goyal2026elt}, we introduce progressive self-distillation by using the deepest exit's prediction as a soft target for shallower exits~\cite{zhang2019beyourownteacher}, yielding 
\vspace{-0.2em}
\begin{equation}
\mathcal{L}_d^{\mathrm{Dis}}=\|\hat v_t^{d}-\operatorname{sg}(\hat v_t^{D})\|_2^2.
\end{equation}
\vspace{-0.2em}
The stop-gradient operator $\operatorname{sg}(\cdot)$ prevents gradients from propagating through the distillation target. We combine both objectives through progressive training:
\vspace{-0.2em}
\begin{equation}
\mathcal{L}_{\mathrm{DiT}} = \mathcal{L}_D^{\mathrm{Flow}} +
\sum_{d=1}^{D-1}\lambda_d\bigl(
\lambda_s\mathcal{L}_d^{\mathrm{Flow}} +
(1-\lambda_s)\mathcal{L}_d^{\mathrm{Dis}}\bigr).
\label{eq:pmd}
\end{equation}

Here, $\lambda_d$ controls the supervision weight for each shallow exit, while $\lambda_s$ gradually decreases during training, shifting supervision from GT velocity to self-distillation as the deepest exit becomes more reliable. Together, PMD enables the Looped Video DiT to benefit from iterative refinement at multiple loop depths, improving denoising predictions while maintaining reliable outputs across different loop depths.

\subsection{Utility-Weighted Regression (UWR)}
\label{sec:weighted_reg}

\paragraph{Loop Routing as Sequential Decision-Making.}

After multi-exit training, we freeze the looped backbone and formulate loop depth allocation as a finite-horizon Markov decision process (MDP)~\cite{black2024ddpo}. Given a text condition $c$ and initial noise $x_0=\epsilon$, at each denoising step $t\in\{0,\ldots,T-1\}$, the router selects a loop depth $d_t\in\{1,\ldots,D\}$ based on the state $s_t$, yielding:
\vspace{-0.5em}
\begin{equation}
\begin{aligned}
x_{t+1} &= \mathcal{E}_\theta(x_t,d_t;t,c),\\
s_{t+1} &= (s_t,d_t,x_{t+1}).
\end{aligned}
\label{eq:rl_transition}
\vspace{-0.2em}
\end{equation}
Since each depth decision affects both the current denoising prediction and subsequent latent states, we represent $s_t$ by the complete denoising history:
\vspace{-0.5em}
\begin{equation}
\mathcal{H}_t=(c,x_0,d_0,\ldots,x_{t-1},d_{t-1},x_t).
\vspace{-0em}
\label{eq:history}
\end{equation}
As shown in Fig.~\ref{fig:router}, we design a \textbf{Loop Routing Transformer} to encode this history~\cite{chen2021decisiontransformer}. The text condition $c$ is encoded using UMT5~\cite{chung2023unimaxfairereffectivelanguage}, historical loop depths are mapped to discrete embeddings, and each video latent is tokenized into 3D spatiotemporal tokens. The Loop Routing Transformer employs block-causal attention, allowing bidirectional attention within each denoising step and causal attention across steps. Given the current state representation $h_t$, the router predicts logits $\ell_t$ over candidate loop depths, defining the routing policy:
\begin{equation}
\pi_\varphi(d_t=d\mid s_t)
=
\operatorname{softmax}(\ell_t)_d.
\label{eq:policy}
\end{equation}
During inference, the selected loop depth $d_t$ determines which exit of the Looped Video DiT backbone produces the velocity prediction.

\vspace{-1em}
\paragraph{Utility-Weighted Policy Initialization.}

To initialize the routing policy, we collect offline denoising trajectories. For each text condition $c$ and initial noise $x_0$, we sample a group of trajectories by exploring different loop-depth allocations across denoising steps. Let $q_i$ denote the final video-quality score of trajectory $i$. We measure its computational cost by the average number of loops:
\begin{equation}
C_i = \frac{1}{T}\sum_{t=0}^{T-1}d_{it}.
\end{equation}
To prioritize generation quality before computational efficiency, we first filter out low-quality trajectories within each group, preventing low-quality trajectories from being favored solely for their lower computational costs. Specifically, we retain trajectories satisfying $q_i\geq \max_i q_i-\delta$, where $q_{\max}=\max_i q_i$ and $\delta$ is the quality tolerance. Let $\mathcal{I}=\{i:q_i\geq q_{\max}-\delta\}$ denote the retained trajectories, treating all retained trajectories equally under SFT would overlook their fine-grained differences in generation quality and computational cost. 
We therefore combine these two factors into a trajectory-level utility score and convert the resulting utilities into normalized training weights through exponential weighting~\cite{peng2019awr}:
\vspace{-0.2em}
\begin{equation}
\begin{aligned}
u_i &= q_i-\lambda_c C_i,\\
w_i &=
\frac{
\mathbf{1}[i\in\mathcal{I}]\exp(\frac{u_i}{\tau})
}{
\sum_{j\in\mathcal{I}}\exp(\frac{u_j}{\tau})
},
\end{aligned}
\end{equation}
where $\lambda_c$ controls the computational cost penalty and $\tau$ is the weighting temperature. The routing policy is then optimized through weighted regression~\cite{peters2007rwr}:
\begin{equation}
\mathcal{L}_\pi =
-\frac{1}{T}\sum_{t=0}^{T-1}\sum_i
w_i\log\pi_\varphi(d_{it}\mid h_{it}).
\end{equation}
This UWR procedure initializes the routing policy by assigning higher weights to trajectories with better quality--cost trade-offs, providing an effective foundation for subsequent online policy optimization.

\begin{table*}[!t]
  \centering
  \begingroup
  \caption{\textbf{VBench and VBench 2.0 results.} For VBench, SC, DD, MS, and AQ denote Subject Consistency, Dynamic Degree, Motion Smoothness, and Aesthetic Quality. For VBench 2.0, CS, Ctrl., HF, and Phys. denote commonsense, controllability, human fidelity, and physics. \textbf{Bold} and \underline{underline} mark the best and second-best scores per metric.}
  \vspace{-0.5em}
  \label{tab:vbench}
  \label{tab:vbench2}
  \footnotesize
  \setlength{\tabcolsep}{2pt}
  \renewcommand{\arraystretch}{1.12}
  \begin{tabular}{
    p{\dimexpr.22\textwidth-4pt\relax}
    >{\centering\arraybackslash}p{\dimexpr.06\textwidth-4pt\relax}
    *{10}{>{\centering\arraybackslash}p{\dimexpr.072\textwidth-4pt\relax}}}
    \toprule
    \multirow{2}{*}[-2.6pt]{\textbf{Model}} & \multirow{2}{*}[-2.6pt]{Params.} & \multicolumn{5}{c}{\textbf{VBench}~\cite{huang2024vbench}} & \multicolumn{5}{c}{\textbf{VBench 2.0}~\cite{zheng2025vbench2}} \\
    \cmidrule(lr){3-7}\cmidrule(lr){8-12}
    & & SC$\uparrow$ & DD$\uparrow$ & MS$\uparrow$ & AQ$\uparrow$ & \textbf{Overall}$\uparrow$ & CS$\uparrow$ & Ctrl.$\uparrow$ & HF$\uparrow$ & Phys.$\uparrow$ & \textbf{Overall}$\uparrow$ \\
    \midrule
    LongCat-Video~\cite{meituanlongcatteam2025longcatvideotechnicalreport} & 13.6B & \underline{95.73} & 59.72 & 97.54 & 60.43 & 77.63 & 61.68 & 26.74 & \underline{85.35} & 45.66 & \underline{53.27} \\
    Wan2.2-5B (Base)~\cite{wan2025wanopenadvancedlargescale} & 5B & 92.16 & \underline{69.44} & 96.30 & 56.30 & 78.29 & 60.47 & 20.92 & 78.72 & 46.23 & 51.80 \\
    Wan2.1-14B~\cite{wan2025wanopenadvancedlargescale} & 14B & 90.20 & 68.06 & 97.80 & 62.37 & 79.90 & 61.68 & 23.53 & 69.66 & 44.13 & 48.07 \\
    LTX-Video-13B~\cite{hacohen2024ltxvideorealtimevideolatent} & 13B & 94.82 & 66.67 & \textbf{99.05} & 62.47 & 79.90 & 56.21 & 18.78 & 84.43 & 37.05 & 47.53 \\
    Wan2.2-5B (Fine-tuned)~\cite{wan2025wanopenadvancedlargescale} & 5B & 95.14 & 61.11 & 98.12 & 60.98 & 80.41 & 61.57 & 22.62 & 81.02 & 47.03 & 52.90 \\
    Wan2.2-14B~\cite{wan2025wanopenadvancedlargescale} & 14B & 93.46 & 61.11 & 98.28 & \textbf{66.88} & \underline{81.92} & \textbf{63.68} & \underline{27.61} & 74.23 & \underline{47.94} & 52.54 \\
    \addlinespace[1.5pt]
    \rowcolor{cvprblue!8}
    \textbf{\genloop{} (Ours)} & 5B & \textbf{96.47} & \textbf{77.78} & \underline{98.50} & \underline{65.67} & \textbf{83.48} & \underline{62.23} & \textbf{28.66} & \textbf{85.80} & \textbf{52.15} & \textbf{54.26} \\
    \bottomrule
  \end{tabular}
  \vspace{-0.8em}
  \endgroup
\end{table*}

\vspace{-0.2em}
\subsection{Utility-Guided Policy Optimization (UGPO)}
\label{sec:ugpo}

Although offline training provides an effective policy initialization, it cannot fully cover the state distribution encountered during actual generation. We therefore further optimize the router through online \textbf{Utility-Guided Policy Optimization (UGPO)}. For each text condition and initial noise $(c,x_0)$, we sample a group of denoising trajectories from the current policy and use the same trajectory-level utility defined in UWR as the reward for online optimization:
\begin{equation}
R_i = q_i-\lambda_c C_i,
\label{eq:online_reward}
\end{equation}
where $\lambda_c$ controls the computation cost penalty. We compute the group-relative advantage $\hat A_i=(R_i-\bar R)/\sigma_R$, where $\bar R$ and $\sigma_R$ are the group mean and standard deviation of rewards. Using the offline policy as a fixed reference $\pi_{\mathrm{ref}}$, we optimize the router with a clipped GRPO objective~\cite{shao2024deepseekmath}:
\begin{equation}
\begin{aligned}
\mathcal J(\varphi)=
\mathbb E_{i,t}\Big[
&\min\big(
\rho_{it}\hat A_i,
\tilde\rho_{it}\hat A_i
\big)\\
&-\beta D_{\mathrm{KL}}\big(
\pi_\varphi(\cdot\mid s_{it})
\|
\pi_{\mathrm{ref}}(\cdot\mid s_{it})
\big)
\Big],
\end{aligned}
\label{eq:grpo}
\end{equation}
where $\rho_{it}=\frac{\pi_\varphi(d_{it}\mid s_{it})}{\pi_{\mathrm{old}}(d_{it}\mid s_{it})}$ and $\tilde\rho_{it}=\operatorname{clip}(\rho_{it},1-\varepsilon,1+\varepsilon)$. Here, $\varepsilon$ and $\beta$ control policy clipping and KL regularization, respectively. Through UGPO, the Loop Routing Transformer further improves its ability to reduce computational cost while maintaining generation quality.

\begin{table}[!t]
  \centering
  \caption{\textbf{Inference latency comparison.} PFLOPs, latency, and Overall score are evaluated on VBench.}
  \label{tab:efficiency_quality}
  \vspace{-0.8em}
  \scriptsize
  \setlength{\tabcolsep}{1pt}
  \renewcommand{\arraystretch}{1.3}
  \begin{tabular}{
    >{\raggedright\arraybackslash}m{\dimexpr.27\columnwidth-2pt\relax}
    >{\centering\arraybackslash}m{\dimexpr.115\columnwidth-2pt\relax}
    >{\centering\arraybackslash}m{\dimexpr.215\columnwidth-2pt\relax}
    >{\centering\arraybackslash}m{\dimexpr.225\columnwidth-2pt\relax}
    >{\centering\arraybackslash}m{\dimexpr.175\columnwidth-2pt\relax}}
    \toprule
    \textbf{Method} & \textbf{Params.} & \textbf{PFLOPs $\downarrow$} & \textbf{Latency (s) $\downarrow$} & \textbf{Overall $\uparrow$} \\
    \midrule
    Wan2.2-5B (FT) & 5B & 17.07 & 28.14 & 80.41 \\
    Wan2.2-14B & 14B & 310.4\,(+1718\%) & 350.5\,(+1146\%) & 81.92\,(+1.51) \\
    Fixed Loop=4 & 5B & 26.78\,(+56.8\%) & 42.72\,(+51.8\%) & 83.63\,(+3.22) \\
    \rowcolor{cvprblue!8}
    \textbf{\genloop{} (Ours)} & 5B & 20.08\,(+17.6\%) & 32.83\,(+16.7\%) & 83.48\,(+3.07) \\
    \midrule
    Routing Transformer & 12.5M & 0.012 & 0.169 & -- \\
    \bottomrule
  \end{tabular}
  \vspace{-1em}
\end{table}

\section{Experiments}
\label{sec:experiments}

\begin{figure}[!t]
  \centering
  \includegraphics[width=0.85\columnwidth]{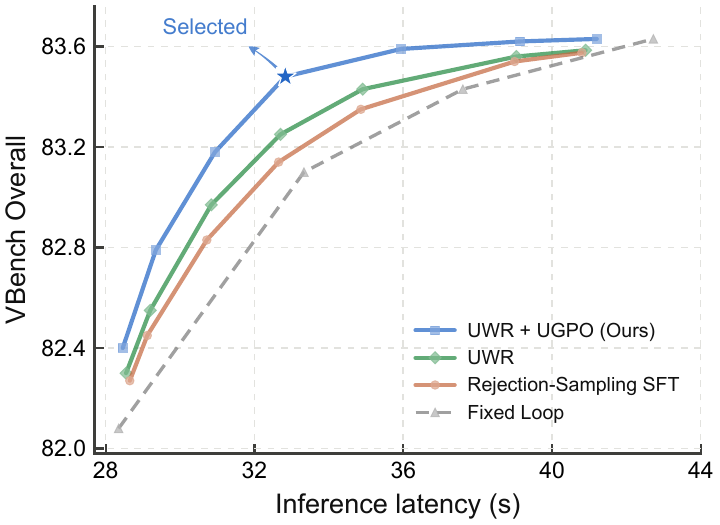}
  \vspace{-0.5em}
  \caption{\textbf{Quality--latency Pareto frontier.}
  We compare VBench Overall scores versus inference latency across different methods.}
  \label{fig:quality_compute_pareto}
  \vspace{-1em}
\end{figure}

\begin{figure*}[!t]
  \centering
  \includegraphics[width=\textwidth]{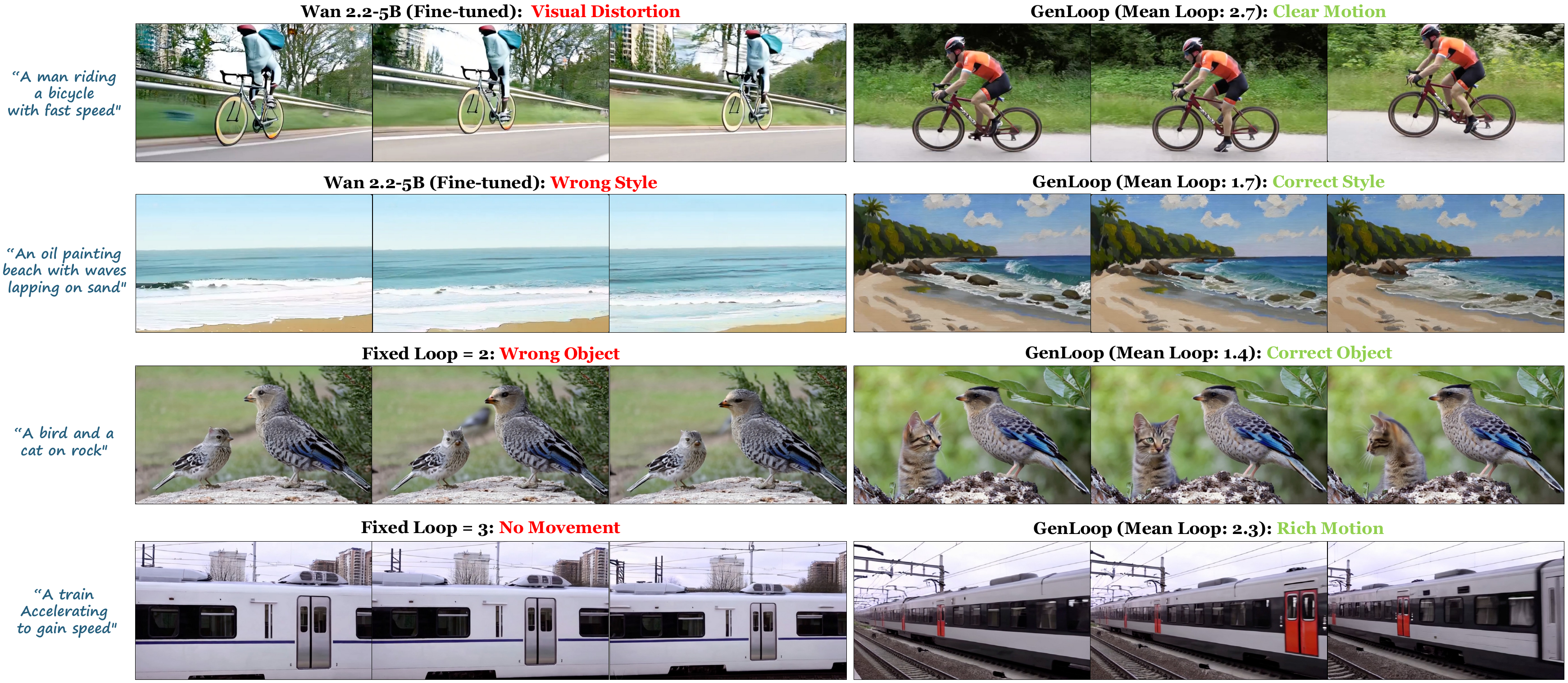}
  \vspace{-1.5em}
  \caption{\textbf{Qualitative comparisons.}
  Compared with fine-tuned Wan2.2-5B, \genloop{} improves motion coherence and visual fidelity. Compared with fixed-depth looping, \genloop{} also achieves better object fidelity and motion dynamics with fewer loops.}
  \label{fig:qualitative_comparison}
  \vspace{-1em}
\end{figure*}

\subsection{Implementation Details}
\label{sec:implementation}

We build \genloop{} on Wan2.2-5B~\cite{wan2025wanopenadvancedlargescale}, with 12 pre-loop layers, 6 shared loop layers executed up to four times, and 12 post-loop layers. All training and inference use $480\times832$ resolution with 121 frames at 24 FPS. Inference uses 50 denoising steps and a classifier-free guidance scale of 5.0. The video quality $q$ combines HPSv3~\cite{ma2025hpsv3} score and a motion score. We train the backbone on 20K videos from OpenVid-1M~\cite{nan2024openvid}. For offline UWR, we sample 5K prompts from the DanceGRPO training prompt set~\cite{xue2025dancegrpo}, and generate 64 candidate trajectories per prompt. Online UGPO uses another 5K prompts from the same prompt set.

\vspace{-0.2em}
\subsection{Quantitative Evaluation}
\label{sec:vbench}

\paragraph{VBench and VBench 2.0.}
We evaluate \genloop{} on VBench~\cite{huang2024vbench} and VBench 2.0~\cite{zheng2025vbench2}. All models are evaluated using videos at a resolution of $480\times832$, with 121 frames at 24 FPS.
As shown in Table~\ref{tab:vbench}, \genloop{} achieves a VBench Overall score of 83.48, outperforming conventional fine-tuning (80.41) and larger video generation models.
On VBench 2.0, \genloop{} also achieves the highest Total score of 54.26, with leading performance in controllability, human fidelity, and physics.
These results demonstrate the effectiveness of \genloop{} in improving video generation quality across diverse evaluation dimensions.

\paragraph{Inference Efficiency.}

Table~\ref{tab:efficiency_quality} compares the computational cost and inference latency of different models. \genloop{} requires only 1.93 loops per denoising step on average, achieving substantially higher generation quality than Wan2.2-5B with only modest increases in computation and latency. Compared with fixed four-loop inference, \genloop{} substantially reduces computational cost and latency while maintaining comparable generation quality. Moreover, the Loop Routing Transformer introduces only 12.5M additional parameters with negligible routing overhead. These results demonstrate that adaptive loop allocation preserves the benefits of deeper computation while substantially improving inference efficiency.

\vspace{-1em}
\paragraph{Quality--Latency Pareto Frontier.}
We vary the computation penalty $\lambda_c$ to obtain quality--latency curves. We also compare rejection-sampling SFT, which selects training trajectories through hard filtering under different computation-cost thresholds. As shown in Fig.~\ref{fig:quality_compute_pareto}, adaptive routing consistently achieves better quality--latency trade-offs than fixed-depth looping. UWR improves upon rejection-sampling SFT, while UWR + UGPO further advances the Pareto frontier, particularly in the low-latency regime, achieving comparable generation quality to fixed four-loop inference at substantially lower latency.

\begin{figure}[!t]
  \centering
  \captionsetup{font=small}
  \makebox[\columnwidth][l]{\hspace*{0.05\columnwidth}\includegraphics[width=0.8\columnwidth]{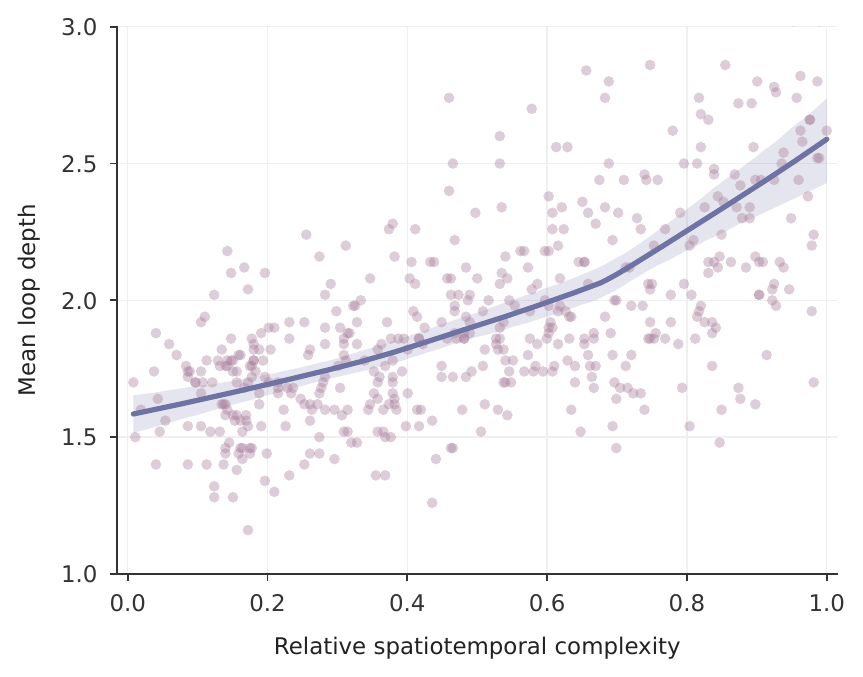}}
  \vspace{-2.3em}
  \caption{\textbf{Correlation between video complexity and loop depth.}}
  \label{fig:complexity_correlation}
  \vspace{-1.5em}
\end{figure}

\subsection{Qualitative Evaluation and Further Analysis}
\label{sec:analysis}

\paragraph{Qualitative Comparisons.}
Fig.~\ref{fig:qualitative_comparison} presents qualitative comparisons of \genloop{} with fine-tuned Wan2.2-5B and fixed-depth looping. Compared with Wan2.2-5B, \genloop{} reduces visual distortions in fast-motion scenarios and better follows the specified visual styles, improving spatiotemporal coherence and text alignment. Compared with fixed-depth looping, \genloop{} achieves better object fidelity and richer motion dynamics with fewer average loops, demonstrating the advantage of adapting computation to the generation state rather than uniformly spreading loop depth.

\newsavebox{\loopcomparisonbox}
\begin{lrbox}{\loopcomparisonbox}
  \begin{minipage}{\textwidth}
\centering
  \includegraphics[width=\textwidth]{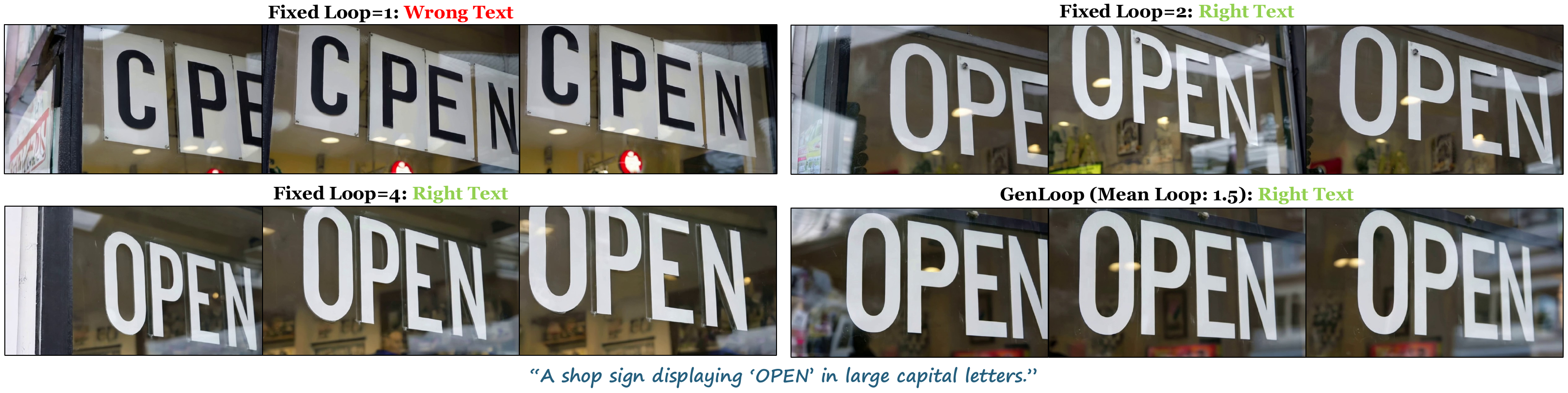}
  \vspace{-2em}
  \captionof{figure}{\textbf{Diminishing returns of loop depth.}
  Increasing loop depth improves text fidelity, but further iterations offer limited benefits. \genloop{} avoids redundant computation through adaptive loop allocation, achieving correct text generation with fewer average loops.}
  \label{fig:loop_text}
  \centering
  \vspace{0.5em}
  \includegraphics[width=\textwidth]{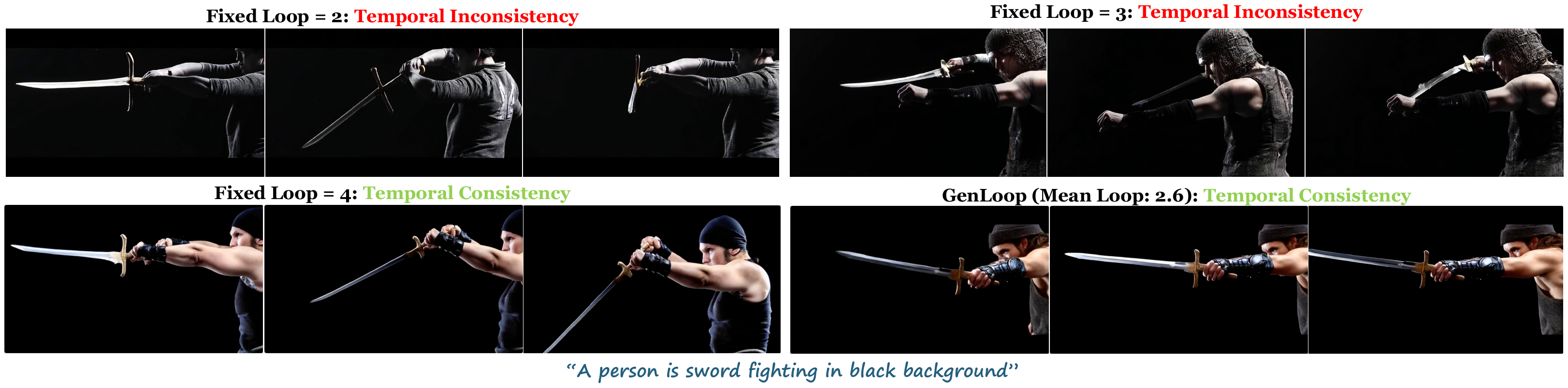}
  \vspace{-2em}
  \captionof{figure}{\textbf{Fixed Loop vs. \genloop{}.} Insufficient fixed loop depths lead to temporal inconsistencies in a challenging scene, while only four loops produce coherent motion. By adaptively allocating loops, \genloop{} achieves comparable results with only 2.6 mean loops.}
  \label{fig:loop_temporal}
  \end{minipage}
\end{lrbox}

\begin{figure*}[!t]
  \centering
  \usebox{\loopcomparisonbox}
\end{figure*}

\vspace{-1em}
\paragraph{Fixed-Depth Looping versus Adaptive Looping.}
As shown in Fig.~\ref{fig:loop_text}, increasing the fixed loop depth from one to two improves text fidelity, while further increasing it to four provides limited additional benefits. \genloop{} achieves correct text rendering with only 1.5 loops on average, avoiding redundant computation. However, more challenging scenarios may require deeper computation. As shown in Fig.~\ref{fig:loop_temporal}, fixed depths of two or three produce temporal inconsistencies in a sword-fighting scene, while four loops yield coherent motion. By adaptively allocating more computation to demanding denoising steps, \genloop{} achieves comparable temporal consistency with only 2.6 loops on average. Together, these results demonstrate that adaptive loop allocation can avoid unnecessary computation in simpler cases while preserving the benefits of deeper computation in challenging scenarios.

\vspace{-1em}
\paragraph{Video Complexity and Loop Allocation.}
As shown in Fig.~\ref{fig:video_complexity}, \genloop{} allocates fewer loops to relatively static scenes, while assigning greater computation to videos with complex motion and dynamic interactions. For quantitative analysis, we sample 500 generated videos and measure their spatiotemporal complexity by averaging normalized Spatial Information (SI) and Temporal Information (TI). SI captures spatial details through Sobel-based edge statistics, while TI measures temporal variations through inter-frame luminance differences~\cite{itut2023p910}. As shown in Fig.~\ref{fig:complexity_correlation}, the mean loop depth exhibits a positive correlation with video complexity, achieving a Pearson coefficient of $r=0.6341$ and a Spearman coefficient of $\rho=0.6402$. These results demonstrate that \genloop{} adapts its computational depth to the spatiotemporal complexity of generated videos.


\begin{figure*}[t]
  \centering
  \captionsetup{font=small}
  \includegraphics[width=\textwidth]{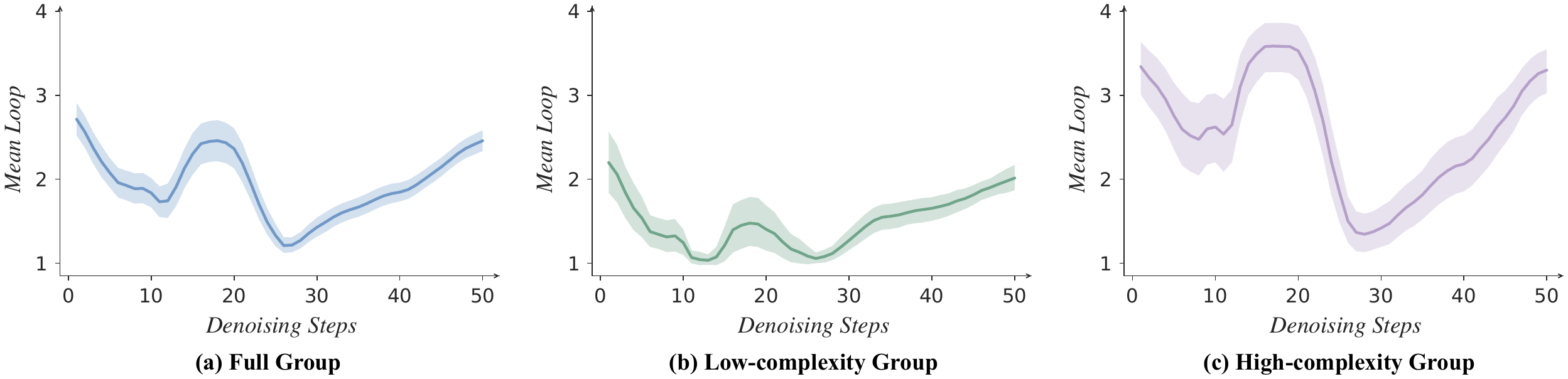}
  \vspace{-2em}
  \caption{\textbf{Temporal loop allocation of \genloop{}.}
  Across the full evaluation set, \genloop{} allocates more loops to early and late denoising stages, while high-complexity videos exhibit a more pronounced computation peak in the intermediate stages.}
  \label{fig:temporal_loop_allocation}
  \vspace{-1em}
\end{figure*}

\newsavebox{\videocomplexitybox}
\begin{lrbox}{\videocomplexitybox}
  \begin{minipage}{\textwidth}
\centering
  \captionsetup{font=small}
  \includegraphics[width=\textwidth]{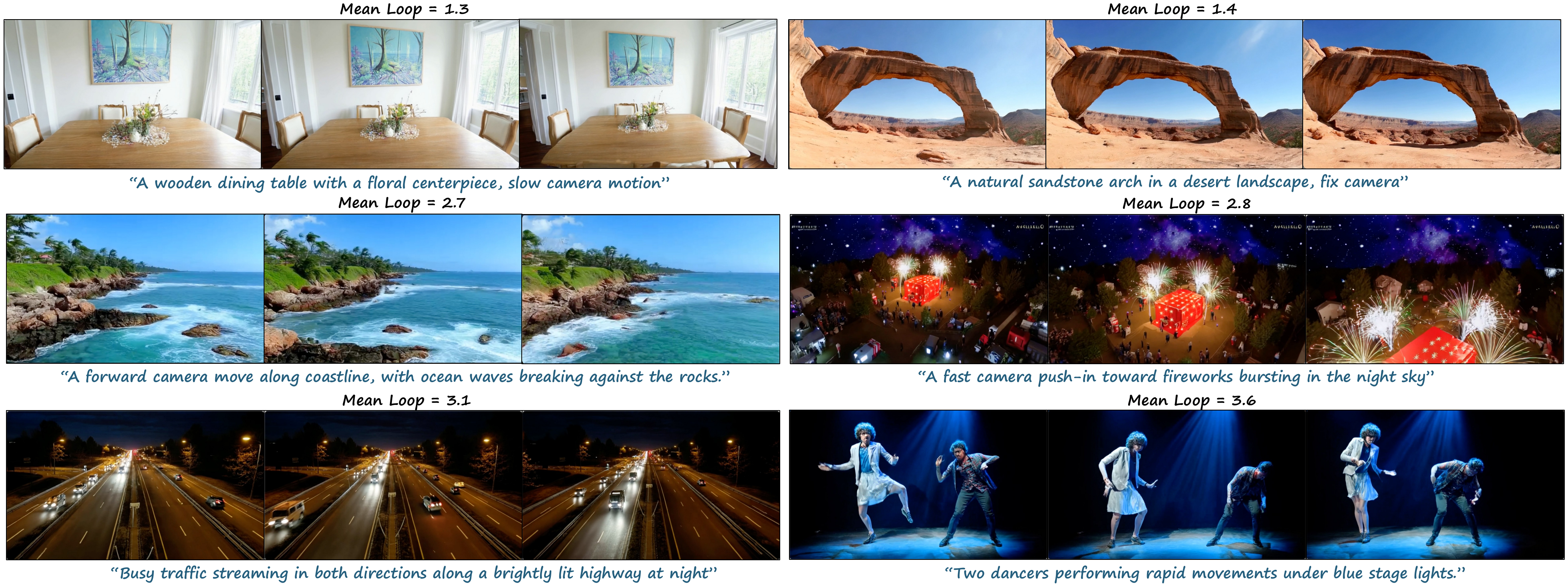}
  \vspace{-1.5em}
  \captionof{figure}{\textbf{Mean loop allocation across video complexities.}
    \genloop{} allocates fewer loops to relatively static scenes, while assigning more computation to videos involving rapid camera motion or dynamic human interactions.
  }
  \label{fig:video_complexity}
  \end{minipage}
\end{lrbox}

\begin{figure*}[t]
  \centering
  \usebox{\videocomplexitybox}
\end{figure*}

\vspace{-1em}
\paragraph{Temporal Loop Allocation.}
To understand the computation allocation of \genloop{}, we analyze the average loop depth at each denoising step. As shown in Fig.~\ref{fig:temporal_loop_allocation}(a), \genloop{} allocates more computation to the early and late denoising stages, consistent with the need to establish coarse scene structures and refine visual details, respectively. Interestingly, we observe an additional computation peak in the early to intermediate denoising stages. To further investigate this, we divide the samples into low- and high-complexity groups based on their relative spatiotemporal complexity. As shown in Fig.~\ref{fig:temporal_loop_allocation}(b) and Fig.~\ref{fig:temporal_loop_allocation}(c), this peak is substantially more pronounced in the high-complexity group. This may reflect the greater computation required to model complex spatiotemporal dependencies during early-to-intermediate denoising. These findings suggest that \genloop{} adapts its computational depth not only to different denoising stages but also to the spatiotemporal complexity.

\subsection{Ablation Studies}

\begin{table}[t]
  \centering
  \caption{\textbf{DiT supervision ablation.}
  Comparison of different supervision strategies across loop depths on VBench Overall.}
  \label{tab:backbone_ablation}
  \vspace{-0.8em}
  \footnotesize
  \setlength{\tabcolsep}{2pt}
  \renewcommand{\arraystretch}{1.18}
  \begin{tabular}{p{\dimexpr.40\linewidth-4pt\relax}*{4}{>{\centering\arraybackslash}p{\dimexpr.15\linewidth-4pt\relax}}}
    \toprule
    \textbf{Supervision} & \mbox{Loop\,=\,1} & \mbox{Loop\,=\,2} & \mbox{Loop\,=\,3} & \mbox{Loop\,=\,4} \\
    \midrule
    Last Loop Supervision & 76.61 & 80.55 & 82.20 & 82.93 \\
    Multi-Exit Supervision & 81.04 & 82.43 & 83.10 & 83.41 \\
    \addlinespace[2pt]
    \rowcolor{cvprblue!8}
    + PMD (Ours) & \textbf{82.08} & \textbf{83.10} & \textbf{83.43} & \textbf{83.63} \\
    \bottomrule
  \end{tabular}
  \vspace{-2em}
\end{table}

\begin{figure}[!t]
  \centering
  \captionsetup{font=small}
  \includegraphics[width=0.85\columnwidth]{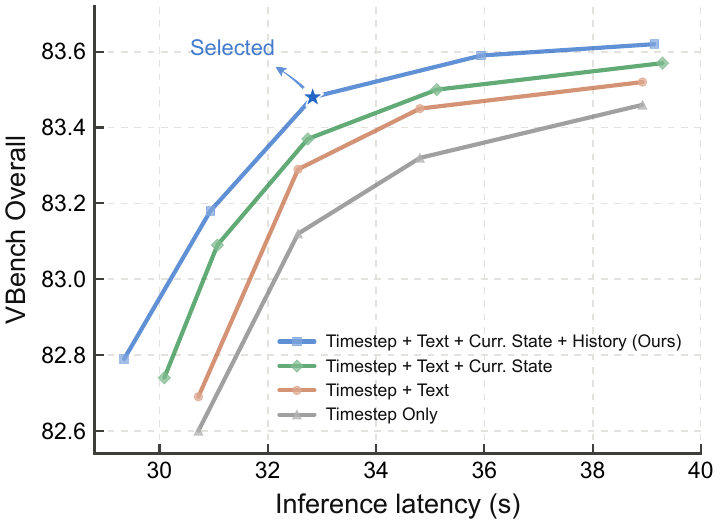}
  \vspace{-0.5em}
  \caption{\textbf{Routing context ablation.}
  Progressively incorporating text conditions, current video latents, and denoising history improves the quality--latency trade-off.}
  \label{fig:router_state_ablation}
\end{figure}

\paragraph{Loop Depth and Multi-Exit Training.}
We compare three training strategies: supervising only the last loop, supervising all exits, and further incorporating our PMD. As shown in Table~\ref{tab:backbone_ablation}, generation quality consistently improves with loop depth. Multi-exit supervision improves the performance of shallow exits, while PMD further enhances generation quality across all depths. Notably, the deepest exit also benefits, suggesting that multi-exit training also improves deeper predictions through shared parameter optimization.

\paragraph{Effect of Routing Context.}
We investigate the effect of different routing conditions by progressively incorporating text conditions, current video latents, and denoising history. As shown in Fig.~\ref{fig:router_state_ablation}, adding the text condition improves generation quality over timestep-only routing. Incorporating the current video latent further improves the quality--latency trade-off, while historical latents and previous loop-depth decisions yield additional gains. These results demonstrate the importance of modeling the evolving denoising trajectory for effective computation allocation, rather than relying solely on timestep information.

\begin{table}[!t]
  \centering
  \captionsetup{skip=4pt}
  \caption{\textbf{Loop configuration ablation.} $l$ denotes the number of looped layers, and $d$ denotes the max loop depth.}
  \label{tab:loop_placement}
  \small
  \setlength{\tabcolsep}{4pt}
  \setlength{\aboverulesep}{1pt}
  \setlength{\belowrulesep}{1pt}
  \renewcommand{\arraystretch}{1.08}
  \begin{tabular}{
    >{\centering\arraybackslash}p{\dimexpr.35\linewidth-8pt\relax}
    >{\centering\arraybackslash}p{\dimexpr.10\linewidth-8pt\relax}
    >{\centering\arraybackslash}p{\dimexpr.10\linewidth-8pt\relax}
    >{\centering\arraybackslash}p{\dimexpr.20\linewidth-8pt\relax}}
    \toprule
    \textbf{Looped Blocks} & $l$ & $d$ & \textbf{Overall}$\uparrow$ \\
    \midrule
    \rowcolor{cvprblue!8}
    \textbf{Mid Blocks} & \textbf{6} & \textbf{4} & \textbf{83.63} \\
    Early Blocks & 6 & 4 & 82.49 \\
    Late Blocks & 6 & 4 & 81.98 \\
    \midrule
    Mid Blocks & 4 & 4 & 83.31 \\
    Mid Blocks & 12 & 4 & 82.45 \\
    \midrule
    Mid Blocks & 6 & 3 & 83.35 \\
    Mid Blocks & 6 & 6 & 83.04 \\
    \bottomrule
  \end{tabular}
\end{table}

\vspace{-0.5em}

\paragraph{Effect of Loop Configuration.}
We investigate three loop configurations: looped block placement, number of looped layers, and loop depth. As shown in Table~\ref{tab:loop_placement}, looping intermediate blocks outperforms looping early or late blocks under matched settings, suggesting that intermediate features are better suited for iterative refinement. Moreover, increasing the number of looped layers or loop depth does not consistently improve generation quality, highlighting the importance of appropriate loop configurations rather than simply increasing computation.

\section{Conclusion}
\label{sec:conclusion}
We presented \genloop{}, a framework that adaptively allocates computation across denoising steps based on evolving generation states. We train a Looped Video DiT with Progressive Multi-Exit Distillation to enable reliable denoising at varying loop depths. By formulating loop-depth allocation as a sequential decision-making problem, we further learn a routing policy through utility-guided offline-to-online optimization. Extensive experiments demonstrate that \genloop{} outperforms larger video generation models while substantially reducing inference latency compared with full-depth looping at comparable generation quality, establishing adaptive loop-depth allocation as an effective approach to efficient, high-quality video generation.

\section*{LLM Usage Statement}
We used OpenAI Codex to assist with code implementation, and also used OpenAI ChatGPT to improve the grammar and readability of the manuscript. The authors take full responsibility for the final manuscript and code.

{\small
\bibliographystyle{ieeenat_fullname}
\bibliography{main}
}
\end{document}